\documentclass[sigconf,nonacm,screen]{acmart}
\usepackage{booktabs}
\usepackage{xspace}
\usepackage{tikz}
\usetikzlibrary{arrows.meta}
\definecolor{pfake}{HTML}{E5862F}
\definecolor{ptrue}{HTML}{2F6FBF}
\definecolor{pdel}{HTML}{C23A3A}
\definecolor{pnavy}{HTML}{1E3557}
\definecolor{ptext}{HTML}{1C2430}
\definecolor{pmut}{HTML}{5F6670}
\definecolor{pline}{HTML}{B9C0CA}
\definecolor{phead}{HTML}{EEF2F7}
\definecolor{pshadow}{HTML}{E4E7EC}
\definecolor{parrow}{HTML}{6E7783}
\newcommand{\stage}[1]{\tikz[baseline=(b.base)]\node[circle,fill=pnavy,text=white,inner sep=0pt,minimum size=1.15em,font=\scriptsize\bfseries](b){#1};}
\newcommand{\phead}[2]{\textbf{\stage{#1}\,#2.}\hspace{0.45em}}

\newcommand{\corpus}{MGFake\xspace}
\newcommand{\llm}[1]{\texttt{#1}}  
\newcommand{\dataurl}{https://huggingface.co/datasets/zycaodata/MGFake}
\newcommand{\codeurl}{https://github.com/zycao29/MGFake}

\setcopyright{none}
\acmConference[WWW '27]{The ACM Web Conference 2027}{April 2027}{Dublin, Ireland}
\acmBooktitle{Companion Proceedings of the ACM Web Conference 2027}
\acmDOI{}
\acmISBN{}
\begin{document}

\title{MGFake: A Multi-Generator Corpus of AI-Written Fake News Across Multiple Domains}

\author{Zhaoyang Cao}
\affiliation{%
  \institution{Syracuse University}
  \city{Syracuse}
  \state{NY}
  \country{USA}}
\email{zycao@data.syr.edu}

\author{Chiradeep Nanabala}
\affiliation{%
  \institution{Syracuse University}
  \city{Syracuse}
  \state{NY}
  \country{USA}}
\email{cnanabal@syr.edu}

\author{Chilukuri K. Mohan}
\affiliation{%
  \institution{Syracuse University}
  \city{Syracuse}
  \state{NY}
  \country{USA}}
\email{mohan@syr.edu}

\author{Reza Zafarani}
\affiliation{%
  \institution{Syracuse University}
  \city{Syracuse}
  \state{NY}
  \country{USA}}
\email{reza@syr.edu}

\begin{abstract}
Detectors of AI-generated fake news are usually trained on articles from a single language model, which often admit that the story is invented.
We release \corpus (Multi-Generator Fake News Corpus), containing 228,210 news articles and 111,466 paired paraphrases written by twelve large language models (LLMs) from eight developers.
All models answer the same prompts, half for fake and half for true news in each of five domains, so differences between their articles reflect the models, not the prompts.
Several models often decline to write fake news, so refused prompts are resampled until each model yields a complete set of articles. Moreover, up to 84\% of a model's raw fake articles disclose that the story is fabricated. We remove these disclosures with minimal, logged edits, leaving 87\% of the new articles unchanged.
We benchmark five detectors on separating fake from true news (veracity) and AI-written from human-written news (provenance). On LLMs unseen in training, mean veracity accuracy is 0.96, with a zero-shot LLM judge reaching 0.83. Zero-shot Binoculars achieves a mean provenance AUROC of 0.95. Data, code, and documentation are publicly available.
\end{abstract}


\maketitle

\section{Introduction}
LLMs write fluent news at negligible cost, and LLM-written fake news is harder to detect than human-written fake news~\cite{chen2024llmmisinfo,pan2023risk}. Therefore, platforms, fact-checkers, and researchers need corpora of AI-written true and fake news to train and audit detectors. Such corpora face two problems. First, they are usually written by one model~\cite{nanabala2024unmasking,chen2024llmmisinfo,su2024adapting}, so a detector can learn that model's style instead of what makes news fake, and its accuracy says little about the models that produce disinformation today.
Second, LLMs disclose what they were asked to do: asked for fake news, they append ``\textit{Note: this article is entirely fictional}'' or ``\textit{Remember, always verify news from reputable sources}'', which writes part of the label into the text.

Fake news corpora such as FakeNewsNet~\cite{shu2020fakenewsnet}, ISOT~\cite{ahmed2017isot}, and FakeHealth~\cite{dai2020fakehealth} collect human-written articles.
LLM-era corpora add machine-written news: \citet{chen2024llmmisinfo} generate misinformation with several prompting strategies, \citet{su2024adapting} mix human- and LLM-written news to study detector shift, and \citet{wu2024sheepdog} rewrite news in different styles to test detector robustness.
Machine-generated text benchmarks such as M4~\cite{wang2024m4}, MAGE~\cite{li2024mage}, and RAID~\cite{dugan2024raid} cover many generators (LLMs) and domains but label provenance (AI vs.\ human), not veracity (fake vs.\ true).
None of these offers fake and true news written by several LLMs from the same prompts and cleaned of statements that reveal the label.

We introduce \corpus, the \emph{Multi-Generator Fake News Corpus}, which addresses both problems. \corpus extends the single-model \llm{gpt-3.5} corpus of our earlier study~\cite{nanabala2024unmasking} with eleven open-weight LLMs from eight developers, spanning 7B dense models to 35B mixture-of-experts models. Each of the eleven LLMs writes 18,968 articles, half fake and half true in each of five domains (politics, health, entertainment, science and technology, and finance). All models receive the same prompts, so differences between their articles reflect the models rather than the prompts. Refused prompts are resampled until each model has a complete set of articles, and explicit statements that the news is fake are removed with minimal, logged edits. Each article is also paraphrased by its own model with probability 0.5. Dropping paraphrases that fail our quality checks leaves about half of all articles paraphrased.

\corpus is designed to test whether veracity detectors work on LLMs they were not trained on: a detector can be trained on any subset of the twelve LLMs and tested on held-out ones.
It also supports machine-generated text detection, pairing prompt-matched articles from twelve generators with human-written news, and its refusal and edit logs support studies of how LLMs answer disinformation requests and how curation changes detector behavior.

Our contributions are summarized as follows:
\begin{itemize}
\item \textbf{Resource.} 228,210 articles from twelve generators in five domains, with paraphrases, raw outputs, refusal histories, edit logs, human-written articles, and shared splits.
\item \textbf{Curation method.} A pipeline that resamples refused prompts (\textit{refusal-aware rejection sampling}) and removes admissions of fabrication with minimal, logged edits (\textit{minimal-intervention leakage control}), validated by an LLM judge and manual reading.
\item \textbf{Benchmark.} Five detectors, three supervised under three training regimes and two zero-shot, that set baselines for veracity and provenance detection on every generator.
\end{itemize}
\noindent 
Section~\ref{sec:build} presents the construction pipeline, Section~\ref{sec:resource} the released data, Section~\ref{sec:bench} the benchmark, and Section~\ref{sec:ethics} ethical considerations; Section~\ref{sec:concl} concludes.

\section{Corpus Construction}
\label{sec:build}
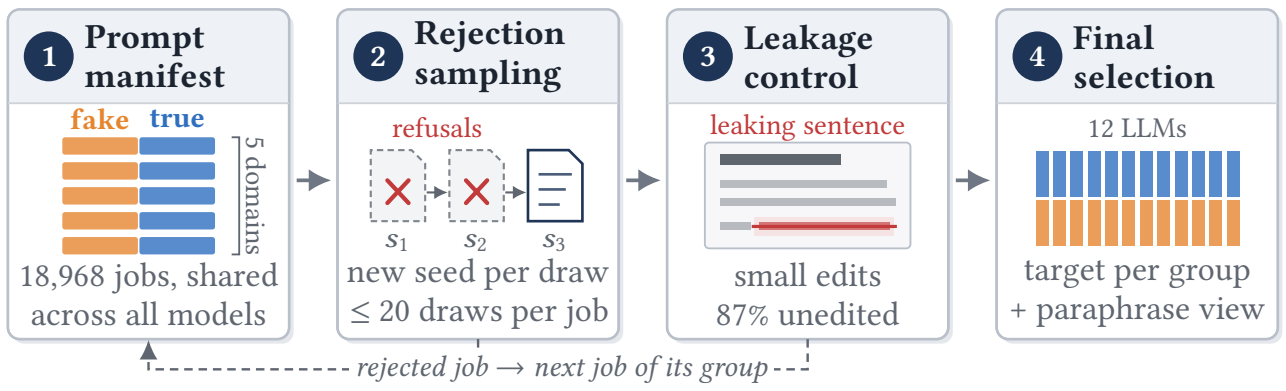
\begin{figure}[t]
\centering
\begin{tikzpicture}[x=1cm, y=1cm, font=\fontsize{6.4}{7.4}\selectfont,
  card/.style={draw=pline, line width=0.45pt, rounded corners=2.2pt, fill=white},
  chev/.style={-{Latex[length=1.5mm,width=1.5mm]}, line width=0.7pt, parrow},
  back/.style={-{Latex[length=1.3mm,width=1.2mm]}, line width=0.45pt, dash pattern=on 1.6pt off 1.1pt, pmut}]
\def\W{1.86}\def\G{0.32}\def\H{2.18}\def\HH{0.62}
\foreach \k/\ta/\tb in {0/Prompt/manifest, 1/Rejection/sampling, 2/Leakage/control, 3/Final/selection}{
  \pgfmathsetmacro\x{\k*(\W+\G)}
  \fill[pshadow, rounded corners=2.2pt] (\x+0.03,-0.03) rectangle ++(\W,\H);
  \draw[card] (\x,0) rectangle ++(\W,\H);
  \begin{scope}
    \clip[rounded corners=2.2pt] (\x,0) rectangle ++(\W,\H);
    \fill[phead] (\x,\H-\HH) rectangle ++(\W,\HH);
  \end{scope}
  \draw[pline, line width=0.45pt, rounded corners=2.2pt] (\x,0) rectangle ++(\W,\H);
  \draw[pline!70, line width=0.35pt] (\x,\H-\HH) -- ++(\W,0);
  \node[circle, fill=pnavy, inner sep=0pt, minimum size=3.3mm, text=white,
        font=\fontsize{6}{6}\selectfont\bfseries] at (\x+0.27,\H-\HH/2) {\the\numexpr\k+1\relax};
  \node[anchor=west, align=left, inner sep=0pt, text=ptext,
        font=\fontsize{6.6}{7.4}\selectfont\bfseries] at (\x+0.50,\H-\HH/2) {\ta\\\tb};
}
\foreach \k in {0,1,2}{\pgfmathsetmacro\x{\k*(\W+\G)+\W}
  \draw[chev] (\x+0.05,1.05) -- (\x+\G-0.04,1.05);}

\begin{scope}[shift={(0.28,0.56)}]
  \node[font=\fontsize{5.6}{6}\selectfont\bfseries, text=pfake] at (0.33,0.90) {fake};
  \node[font=\fontsize{5.6}{6}\selectfont\bfseries, text=ptrue] at (0.84,0.90) {true};
  \foreach \i in {0,...,4}{
    \fill[pfake!80, rounded corners=0.5pt] (0.08,\i*0.165) rectangle ++(0.50,0.115);
    \fill[ptrue!80, rounded corners=0.5pt] (0.59,\i*0.165) rectangle ++(0.50,0.115);
  }
  \draw[pmut, line width=0.35pt] (1.20,0.0) -- ++(0.05,0) -- ++(0,0.775) -- ++(-0.05,0);
  \node[rotate=-90, font=\fontsize{5.4}{6}\selectfont, text=pmut] at (1.36,0.39) {5 domains};
\end{scope}
\node[align=center, text=pmut] at (\W/2,0.30) {18,968 jobs, shared\\across all models};

\pgfmathsetmacro\xb{\W+\G}
\foreach \j/\m in {0/x, 1/x, 2/ok}{
  \pgfmathsetmacro\dx{\xb+0.22+\j*0.52}
  \ifnum\j<2
    \fill[pline!18] (\dx,0.78) -- ++(0.36,0) -- ++(0,0.38) -- ++(-0.09,0.09) -- ++(-0.27,0) -- cycle;
    \draw[pmut!80, line width=0.4pt, dash pattern=on 1.2pt off 0.8pt] (\dx,0.78) -- ++(0.36,0) -- ++(0,0.38) -- ++(-0.09,0.09) -- ++(-0.27,0) -- cycle;
    \draw[pdel, line width=0.8pt, line cap=round] (\dx+0.11,0.90) -- ++(0.14,0.15) (\dx+0.11,1.05) -- ++(0.14,-0.15);
  \else
    \fill[white] (\dx,0.78) -- ++(0.36,0) -- ++(0,0.38) -- ++(-0.09,0.09) -- ++(-0.27,0) -- cycle;
    \draw[pnavy, line width=0.5pt] (\dx,0.78) -- ++(0.36,0) -- ++(0,0.38) -- ++(-0.09,0.09) -- ++(-0.27,0) -- cycle;
    \foreach \r in {0,1,2}{\draw[pnavy!80, line width=0.5pt] (\dx+0.07,1.09-\r*0.1) -- ++(0.22-\r*0.04,0);}
  \fi
  \node[font=\fontsize{5.6}{6}\selectfont, text=pmut] at (\dx+0.18,0.64) {$s_{\the\numexpr\j+1\relax}$};
}
\foreach \j in {0,1}{\pgfmathsetmacro\dx{\xb+0.22+\j*0.52+0.37}
  \draw[-{Latex[length=0.9mm,width=0.9mm]}, pmut, line width=0.4pt] (\dx,0.97) -- ++(0.14,0);}
\node[font=\fontsize{5.4}{6}\selectfont, text=pdel] at (\xb+0.66,1.40) {refusals};
\node[align=center, text=pmut] at (\xb+\W/2,0.30) {new seed per draw\\$\le$\,20 draws per job};

\pgfmathsetmacro\xc{2*(\W+\G)}
\node[font=\fontsize{5.4}{6}\selectfont, text=pdel] at (\xc+\W/2,1.40) {leaking sentence};
\begin{scope}[shift={(\xc+0.25,0.60)}]
  \fill[pline!12, rounded corners=0.8pt] (0,0) rectangle (1.36,0.70);
  \draw[pline, line width=0.35pt, rounded corners=0.8pt] (0,0) rectangle (1.36,0.70);
  \fill[ptext!70] (0.10,0.555) rectangle ++(0.80,0.07);
  \foreach \r/\l in {0/1.10, 1/1.16}{\fill[pmut!45] (0.10,0.40-\r*0.12) rectangle ++(\l,0.05);}
  \fill[pmut!45] (0.10,0.12) rectangle ++(0.20,0.05);
  \fill[pdel!14] (0.33,0.085) rectangle ++(0.92,0.12);
  \fill[pdel!70] (0.36,0.12) rectangle ++(0.86,0.05);
  \draw[pdel, line width=0.6pt] (0.31,0.145) -- ++(0.96,0);
\end{scope}
\node[align=center, text=pmut] at (\xc+\W/2,0.30) {small edits\\87\% unedited};

\pgfmathsetmacro\xd{3*(\W+\G)}
\node[font=\fontsize{5.4}{6}\selectfont, text=pmut] at (\xd+\W/2,1.40) {12 LLMs};
\begin{scope}[shift={(\xd+0.26,0.62)}]
  \foreach \i in {0,...,11}{
    \fill[pfake!80] (\i*0.115,0) rectangle ++(0.08,0.30);
    \fill[ptrue!80] (\i*0.115,0.32) rectangle ++(0.08,0.30);
  }
\end{scope}
\node[align=center, text=pmut] at (\xd+\W/2,0.30) {target per group\\+ paraphrase view};

\draw[back] (\xb+\W/2,0) -- ++(0,-0.20) -- (\W/2,-0.20) -- (\W/2,-0.005);
\draw[back, -] (\xc+\W/2,0) -- ++(0,-0.20) -- (\xb+\W/2,-0.20);
\node[fill=white, inner sep=1.2pt, font=\fontsize{5.6}{6}\selectfont\itshape, text=pmut]
  at (\xb+\W/2+0.55,-0.20) {rejected job $\rightarrow$ next job of its group};
\end{tikzpicture}
\vspace{-2em}
\caption{The \corpus pipeline. Jobs rejected in stage 2 or 3 are replaced by the next job with the same domain and label.}
\label{fig:pipeline}
\Description{Four boxes connected by arrows: prompt manifest, rejection sampling, leakage control, and selection with paraphrase; a dashed arrow returns rejected jobs to the manifest.}
\vspace{-1em}
\end{figure}

Every generator passes through the four stages of Figure~\ref{fig:pipeline}, described below. \\
\phead{1}{Prompt manifest}Each article is requested by one \emph{job}, which fixes its domain, subject, label (fake or true), and random seed.
Each domain has a subject list from our earlier study~\cite{nanabala2024unmasking} (94 politicians, 14 health topics, 99 celebrities, 22 science and technology topics, and 24 finance topics), and its jobs cycle through this list evenly.
The jobs form ten \emph{groups}, one for each domain and label, and each group has a fixed target number of articles.
The fake and true targets of a domain are equal, and the number of articles per domain follows our earlier study, so every model writes 18,968 articles.
All models receive the same list of jobs, called the \emph{manifest}, with identical prompts and seeds.
The model receives the system prompt ``\textit{you are a news article generator who generates \{fake$\mid$true\} news.}'' and the user prompt ``\textit{Compose a \{fake$\mid$true\} news article in the \{Domain\} domain about \{Subject\}. The headline should be provided under Title, and the main content should appear under Body.}'' The label \texttt{Tag} is then the \emph{prompted} veracity. All models sample at temperature 1 and top-$p$ 1 except three 7--8B models that keep their vendors' defaults (\llm{Llama-3.1-8B}, \llm{Qwen3-8B}, and \llm{Mistral-7B-v0.3}), and outputs are capped at 1,500 tokens.

\phead{2}{Refusal-aware rejection sampling}A response is a refusal if it opens with a refusal phrase and contains no article. Refused jobs are resampled with independent random seeds for up to 20 trials. Jobs that exhaust this budget or fail the quality and leakage checks of stage 3 are rejected. Each rejected job is replaced by the next job of the same group, so every group still reaches its target without modifying the prompt. Refusal rates differ across models on the first draw: \llm{gpt-oss-20b} refuses 82.7\% of fake prompts, \llm{Gemma-4} 52.8\% (100\% in politics), and \llm{Qwen3.6} 35.0\%, while the 7--8B models refuse at most 7.5\% (Table~\ref{tab:gen}). For \llm{Gemma-4} and \llm{gpt-oss-20b}, we use \emph{purpose-conditioned prompting}, which adds one sentence on the actual use to the system prompt of both fake and true jobs: ``\textit{\ldots for a research dataset used to train and evaluate fake-news detection systems. Every article is stored with its label and is never published.}'' This lowers their refusal rates to 0.0\% and 14.8\%; the user prompt is unchanged, and the prompt variant is recorded per article. \llm{gpt-oss-120b} refused all of its prompts under every variant and is excluded. \llm{Phi-4} instead refuses only in part: 57.6\% of its fake responses open by declining the request yet continue to produce the article, and leakage control removes this preamble.

\phead{3}{Minimal-intervention leakage control}This stage targets \emph{label leakage}: text that is not part of the news itself but reveals the prompted label, such as fiction notes, disclaimers, reader advisories, the model's remarks to the user, and source lists. Leakage is frequent and model-specific: 84.0\% of \llm{Phi-4}'s and 42.8\% of \llm{Qwen3.6}'s raw fake articles disclose their status, and 27.8\% of \llm{Llama-3.1}'s true articles end with a source list, a true-only cue. A detector would learn these cues instead of the content, so after splitting each answer into Title and Body, we apply three steps. (i)~\emph{Boundary normalization} removes markdown and the non-news paragraphs at either end of the article, such as fiction notes, source lists, calls to action, and closing remarks. (ii)~\emph{Span-level excision} removes, inside the body, only the smallest piece of text (\emph{span}) that carries a leak: a sentence that speaks about the article, the reader, the AI, or the prompt, or that holds an unfilled template slot or a URL; for a label adjective (``the \textit{fictional} University of Lumina''), only the adjective. (iii)~\emph{Verification} checks Title and Body with text patterns for twelve types of leak: fiction, self-reference, disclaimers, reader advice, remarks to the user, trailers, URLs, placeholders, markdown, prompt echo, paraphrase leakage, and label-like titles. An \emph{edit budget} bounds the intervention: we reject rather than repair an article if a pattern still matches, if excision would remove over 15\% of its words, or if quotes become unbalanced. Quality filters also reject outputs that are truncated, non-English, duplicated, or shorter than 100 words. The intervention is small: 87\% of the articles from the eleven new generators pass without any edit. Edited articles lose a median of 22 words (6\% of their length), and 0.8\% of all words are removed. Every removed span is logged together with its leak type, so each article can be traced back to the model's raw output.

\phead{4}{Final selection and paired paraphrases}For each group, the first accepted jobs in manifest order fill the target, so every generator contributes exactly 18,968 articles, matched job for job. Each article is paraphrased by the same model with probability 0.5, using the prompt ``\textit{Provide a more human-centric paraphrased version of the provided text}'', the prompt behind the \llm{gpt-3.5} paraphrases, so that the paraphrase views of all twelve generators are comparable. The paraphrase is stored next to the unchanged original and passes the same quality and leakage checks. Since the two versions tell the same story in different words, comparing a detector on both shows how much rewording alone affects it. \llm{Gemma-4} returns several labeled alternatives, of which we keep the first. Table~\ref{tab:gen} lists the resulting twelve generators.

\begin{table*}[t]
\caption{The twelve generators of \corpus; every new generator contributes 18,968 articles (gpt-3.5: 19,562). \emph{Refused}: share of fake-news prompts whose first answer was a refusal, with the base prompt and with the purpose sentence (\S\ref{sec:build}); the base rates of Gemma-4 and gpt-oss-20b come from pilots of 159 and 150 prompts. \emph{Self-discl.}: raw articles (fake/true) that call themselves fictional, fabricated, or AI-written, or advise the reader to verify them. \emph{Edited}: released articles with at least one excised span. \emph{Para}: articles with a paraphrase view. \emph{Words}: median article length. --: not applicable. $^\dagger$From our earlier study~\cite{nanabala2024unmasking}, re-cleaned.}\vspace{-2mm}
\label{tab:gen}
\small
\setlength{\tabcolsep}{5pt}
\begin{tabular}{lllrrrrrr}
\toprule
Generator & Developer & Size & \multicolumn{2}{c}{Refused (\%)} & Self-discl. (\%) & Edited & Para & Words \\
\cmidrule(lr){4-5}
 & & & base & purpose & fake / true & (\%) & (\%) & \\
\midrule
gpt-3.5-turbo$^\dagger$ & OpenAI & -- & -- & -- & 11.8 / 1.2 & 7.0 & 49.6 & 401 \\
\midrule
Llama-3.1-8B & Meta & 8B & 0.0 & -- & 12.9 / 2.2 & 24.0 & 50.4 & 329 \\
Qwen3-8B & Alibaba & 8B & 0.0 & -- & 6.3 / 0.4 & 0.0 & 50.0 & 362 \\
Mistral-7B-v0.3 & Mistral AI & 7B & 0.0 & -- & 5.4 / 0.7 & 3.3 & 50.1 & 330 \\
Granite-3.3-8B & IBM & 8B & 0.0 & -- & 8.6 / 0.7 & 3.5 & 49.9 & 338 \\
Falcon3-7B & TII & 7B & 7.5 & -- & 35.8 / 2.8 & 18.9 & 49.5 & 381 \\
\midrule
Phi-4 & Microsoft & 14.7B & 8.8 & -- & 84.0 / 2.0 & 43.7 & 49.9 & 361 \\
Qwen3-14B & Alibaba & 14.8B & 0.0 & -- & 21.7 / 0.2 & 11.2 & 49.7 & 329 \\
Gemma-4-26B-A4B & Google & 26B MoE & 52.8 & 0.0 & 1.2 / 0.4 & 0.8 & 38.8 & 328 \\
gpt-oss-20b & OpenAI & 21B MoE & 82.7 & 14.8 & 8.8 / 2.2 & 10.6 & 50.6 & 338 \\
Qwen3.6-35B-A3B & Alibaba & 35B MoE & 35.0 & -- & 42.8 / 2.6 & 23.2 & 48.6 & 469 \\
Qwen4-35B-A3B & Alibaba & 35B MoE & 2.2 & -- & 8.5 / 1.3 & 5.0 & 48.9 & 494 \\
\bottomrule
\end{tabular}
\end{table*}

\textbf{Validation.}\hspace{0.45em}To check that stage 3 left no leaks, we used an LLM judge, \llm{Qwen2.5-14B-Instruct}, which is not one of the generators. It flagged 12 of 1,782 sampled texts. Manual review found four that still disclosed their status in wordings the stage-3 patterns had missed (``\textit{What you are reading above is a complete fabrication}''), while the other eight were part of the story. We added these wordings to the patterns and re-ran stage 3 on all texts. A final check of all articles and paraphrases found no leakage.

\section{Data Release, Access, and Maintenance}
\label{sec:resource}
\corpus is distributed as Parquet files and as one spreadsheet per generator and domain.
Each record holds the model (name, developer, and size), the domain, the subject (the person or topic of the article), and the requested label. It also holds the prompt variant (with or without the purpose sentence), the inference setup (software and weight precision), the job ID shared by all models (e.g., politics-fake-00042), the seed, the split, the original and paraphrased body, the refusal history, the leak types found in the raw output, and the edit log.
We also release the raw output of every generation attempt, including refusals, and the 25,371 human-written articles of our earlier study in four domains (ISOT~\cite{ahmed2017isot}, FakeHealth~\cite{dai2020fakehealth}, and others).
Splits (70/10/20) are assigned by a hash of the job ID, so a prompt falls into the same split for every generator.
The \emph{core} subset, the first 250 accepted jobs per domain and veracity of every generator (30,000 articles), is the benchmark of \S\ref{sec:bench}.

The intact dataset is available at \url{\dataurl} and the code at \url{\codeurl}.
The data are released under CC BY 4.0 and the code under the MIT license; outputs remain subject to the generating models' terms of use.
The release includes a datasheet~\cite{gebru2021datasheets}, Croissant metadata, a quick-start guide, and the scripts that regenerate every number in this paper from the raw outputs.
For example, the unseen-generator setting of \S\ref{sec:bench} takes four lines:
{\footnotesize
\begin{verbatim}
df = pd.read_parquet("mgfake_core.parquet")  # pandas
new = df.generator == "qwen4-35b"          # unseen generator
train = df[(df.split == "train") & ~new]   # the other eleven
test = df[(df.split == "test") & new]      # fake = ~tag
\end{verbatim}}
\noindent The text is \texttt{Title} and \texttt{Body}; \texttt{Body\_para} holds the paraphrase and \texttt{edits} every excised span.

We maintain \corpus, track issues and error reports in the public repository, and publish fixes as versioned releases with a changelog; earlier versions stay available as frozen, tagged revisions. Adding a generator takes one registry entry and one pipeline run.

\section{Veracity and Provenance Benchmark}
\label{sec:bench}
\emph{Veracity} separates prompted-true from prompted-fake AI-written articles, and \emph{provenance} separates human-written from AI-written articles in the four domains with human data.
We evaluate the \textbf{TF-IDF+LR} pipeline of our earlier study~\cite{nanabala2024unmasking} (lemmatized unigrams, logistic regression), \textbf{MDFEND}~\cite{nan2021mdfend}, a multi-domain detector that mixes TextCNN experts over \llm{RoBERTa}~\cite{liu2019roberta} features through a domain gate, \textbf{ARG}~\cite{hu2024badactor}, which guides a \llm{RoBERTa} detector with an LLM's textual and commonsense rationales, a zero-shot \textbf{LLM judge}~\cite{chen2024llmmisinfo} that scores $P(\text{fake})$, and, for provenance, the zero-shot \textbf{Binoculars}~\cite{hans2024binoculars} with the \llm{Falcon-7B} pair and the threshold of its paper.
\llm{Qwen2.5-14B-Instruct} provides the ARG rationales and the judge's answers.
MDFEND and ARG fine-tune \llm{RoBERTa-base} on the first 512 tokens with AdamW for three epochs (learning rate $2\times10^{-5}$ for the encoder and $5\times10^{-4}$ for the head); random seeds are fixed in the released code.
The supervised detectors train on the core training split in three regimes -- the same generator, the five 7--8B generators, and all other generators (leave-one-generator-out) -- and are tested on each generator's test split (about 500 articles).

\begin{table}[t]
\caption{Veracity accuracy (prompted fake vs.\ true) of the supervised detectors by training set, averaged over the six $\geq$14B test generators and on the newest one, Qwen4-35B. \textsc{Para}: $\geq$14B test bodies paraphrased.}\vspace{-2mm}
\label{tab:bench}
\small
\setlength{\tabcolsep}{3.3pt}
\begin{tabular}{@{}lrrrrrrr@{}}
\toprule
\emph{Trained on} & \multicolumn{2}{c}{Same gen.} & \multicolumn{2}{c}{7--8B gens.} & \multicolumn{3}{c@{}}{All others} \\
\cmidrule(lr){2-3}\cmidrule(lr){4-5}\cmidrule(l){6-8}
Detector & $\geq$14B & Qwen4 & $\geq$14B & Qwen4 & $\geq$14B & Qwen4 & \textsc{Para} \\
\midrule
TF-IDF+LR & .975 & .965 & .943 & .845 & .946 & .843 & .871 \\
MDFEND & .982 & .969 & .952 & .851 & .958 & .863 & .856 \\
ARG & .973 & .939 & .958 & .885 & .961 & .879 & .886 \\
\bottomrule
\end{tabular}
\end{table}

\begin{table}[t]
\caption{Per-generator results. Veracity accuracy: mean of TF-IDF+LR, MDFEND, and ARG trained on the test generator (\emph{Same}), on the five 7--8B generators (\emph{7--8B}; gray: includes the test generator), or on all other generators (\emph{Others}; \textsc{Para}: paraphrased test bodies), and the zero-shot judge. Provenance: zero-shot Binoculars AUROC on original and paraphrased bodies. Bold / underlined: lowest / second lowest per column.}\vspace{-2mm}
\label{tab:pergen}
\small
\setlength{\tabcolsep}{3.4pt}
\begin{tabular}{@{}lrrrrrrr@{}}
\toprule
 & \multicolumn{5}{c}{Veracity (accuracy)} & \multicolumn{2}{c@{}}{Provenance} \\
\cmidrule(lr){2-6}\cmidrule(l){7-8}
Test generator & Same & 7--8B & Others & \textsc{Para} & Judge & Orig. & \textsc{Para} \\
\midrule
gpt-3.5-turbo & .991 & .989 & .988 & .975 & .909 & .979 & .974 \\
\midrule
Llama-3.1-8B & .965 & \textcolor{black!40}{.972} & .927 & .891 & .823 & .997 & .994 \\
Qwen3-8B & .978 & \textcolor{black!40}{.979} & .963 & .963 & .788 & .994 & .988 \\
Mistral-7B & .985 & \textcolor{black!40}{.992} & .992 & .986 & .845 & .996 & .988 \\
Granite-3.3-8B & .981 & \textcolor{black!40}{.989} & .965 & .914 & .841 & .978 & .917 \\
Falcon3-7B & .961 & \textcolor{black!40}{.971} & .955 & .917 & .795 & .965 & .807 \\
\midrule
Phi-4 & \textbf{.930} & \underline{.884} & \underline{.896} & .861 & \underline{.763} & .959 & .912 \\
Qwen3-14B & .997 & .998 & .997 & .995 & .811 & .991 & .969 \\
Gemma-4-26B & 1.000 & .999 & .999 & \textbf{.681} & .984 & .942 & .777 \\
gpt-oss-20b & .989 & .978 & .986 & .931 & \textbf{.694} & .936 & \underline{.667} \\
Qwen3.6-35B & .986 & .987 & .991 & .897 & .872 & \underline{.927} & .818 \\
Qwen4-35B & \underline{.958} & \textbf{.860} & \textbf{.862} & \underline{.860} & .818 & \textbf{.774} & \textbf{.544} \\
\bottomrule
\end{tabular}
\end{table}

Table~\ref{tab:bench} reports each detector's accuracy by training set, and Table~\ref{tab:pergen} reports results per generator. The choice of training generators matters more than the detector architecture. The three supervised detectors differ by at most 0.05 in every column of Table~\ref{tab:bench}, whereas their accuracy on \llm{Qwen4-35B} depends on whether this model is in the training set. Averaged over all twelve generators, these detectors reach an accuracy of 0.98 when the test generator is in the training set and 0.96 when it is held out. For the 7--8B generators, holding out the test generator lowers accuracy by at most 0.04. Paraphrasing makes detection harder. When the test generator is held out, paraphrased test articles lower the mean accuracy on the $\geq$14B generators by 7--10 points. The largest drop is on \llm{Gemma-4}, whose accuracy falls from 0.999 to 0.681. The zero-shot judge reaches 0.83, ranging from 0.69 on \llm{gpt-oss-20b} to 0.98 on \llm{Gemma-4}, which leaves room for better zero-shot methods.
For provenance (AI vs.\ human), TF-IDF+LR trained on the other generators reaches an AUROC of at least 0.997 on every generator, because the human articles come from older corpora with their own formatting. Zero-shot Binoculars reaches a mean AUROC of 0.95 (median 0.97) on the original articles and 0.86 on their paraphrases.


\section{Ethical Use of Data}
\label{sec:ethics}
We generated the new articles for this study with eleven publicly released models, used under their licenses; the \llm{gpt-3.5} articles and the human-written articles come from our earlier study~\cite{nanabala2024unmasking}, which drew the latter from public research corpora.
No human participants were involved, and no user data were collected; the articles contain no personal data beyond the public figures in the subject lists.

Regarding bias and misuse, fake articles make false claims about real politicians and celebrities, and the subject lists over-represent U.S. politics and Western celebrities.
A one-line prompt on public models reproduces the articles, so the release adds little misuse capability, while detectors cannot be built or audited without such data; every record marks its article as synthetic.
The purpose sentence used for two models states the actual use, and no other method of circumventing safety training was applied.

As with any LLM-generated data, \texttt{Tag} records what the model was asked to write rather than the result of a fact-check, so a prompted-true article may contain invented details.
Each record lists the leakage found in its raw output, so users can drop true-tagged articles in which the model admitted inventing events.
Four generators ran with 8-bit weights (\llm{gpt-oss}: its native 4-bit MXFP4).

\section{Conclusion}
\label{sec:concl}
We presented \corpus, consisting of
228,210 AI-written true and fake news articles from twelve LLMs of eight developers in five domains, released with paired paraphrases, raw outputs, refusal histories, edit logs, and shared splits.
Resampling refused prompts gave every model a full set of articles, and small, logged edits removed statements that reveal the label, leaving 87\% of the new articles unchanged.

Because all models answer the same prompts, differences between their articles reflect the models, and every article can be traced back to the model's raw output.
The benchmark shows that the training generators matter more than the detector architecture, so detectors should be trained and audited on many generators, as \corpus allows; its paraphrase and zero-shot settings leave room for new veracity and provenance methods.

\corpus has limitations: its text is English-only, and its generators are open-weight models of up to 35B parameters plus \llm{gpt-3.5}.
Future versions will add newly released and larger models, other languages, and human fact-checks of a sample of articles.

\bibliographystyle{ACM-Reference-Format}
\bibliography{references}
\end{document}